# Beyond accuracy: Seed variance, lesion localisation and cross-dataset failure of CNN and YOLO classifiers for tuberculosis detection on chest X-rays

*Nimai Chand Das Adhikari[a] *, Arpana Alka[b]*
*[a] Azure Migrate, Microsoft, Hyderabad, India*
*[b] Department of Computer Science and Automation, Indian Institute of Science, Bengaluru, India*
** Corresponding author: dasadhikari.nimaichand@gmail.com*

## Abstract

Deep learning models for tuberculosis (TB) detection on chest X-rays routinely report accuracies above 98% on public benchmarks. We asked whether these scores can guide model choice. Three ImageNet-pretrained CNNs (ResNet50, DenseNet121, EfficientNet-B0) and three lightweight YOLO classifiers (YOLOv8n, YOLO11n, YOLO12n) were trained under one protocol on TBX11K (8,400 images) and NIAID TB (4,200 images). Beyond accuracy, we measured paired significance and seed-to-seed variance, validation-chosen thresholds and predictive values, Grad-CAM agreement with radiologist boxes, bidirectional cross-dataset performance with a shortcut probe, and CPU latency. On the 1,680-image TBX11K test set, five ImageNet-pretrained models scored 98.6–99.1% accuracy, with no significant pairwise difference after Holm correction. Retraining one CNN moved TB sensitivity by up to 6.9 points, against a 2.0-point gap between architecture means. YOLO12n reached 89.4% TB sensitivity with a COCO-pretrained backbone but 79.4% from scratch. Grad-CAM peaks fell inside a radiologist box in 53% of TB images for YOLOv8n but 6% for ResNet50. TBX11K-trained models kept 22–85% TB sensitivity on NIAID, and NIAID-trained models detected 1–8% of TBX11K TB cases. A logistic regression on $8 \times 8$-pixel thumbnails separated TB from normal with AUC 0.986 on NIAID, revealing strong acquisition shortcuts. YOLO11n matched the best CNN with 1.5 M parameters and 15 ms CPU latency. Accuracy on these benchmarks is saturated; variance, localisation and transfer should be reported before a model is called deployable.

## 1 Introduction

Tuberculosis remains the world’s leading infectious killer, with an estimated 10.6 million people falling ill and 1.13 million deaths in 2025 [1]. The World Health Organization (WHO) recommends computer-aided detection (CAD) of chest X-rays for TB screening and triage in people aged 15 and over [2]. Commercial CAD products have matched or exceeded human readers in independent evaluations [3], and research models have done so on hospital data [4–6]. Much of the academic literature, however, trains and tests on a few public datasets, chiefly Shenzhen, Montgomery [7], TBX11K [8] and the NIAID/Qatar TB collection [9].

On these datasets, reported accuracies have converged at 96–99.6% [10–15]. When every model scores near the ceiling, the headline number no longer separates models, and a new architecture’s 0.3-point gain may sit inside the noise of training itself [16, 17]. Near-ceiling scores can also hide the wrong reasons for success. Chest X-ray classifiers have been shown to exploit hospital markers, laterality tokens and acquisition differences rather than pathology [18–21], and to lose much of their performance on data from another site [18, 22].

This study does not propose a new architecture. It asks a deployment question instead: given a set of strong pretrained classifiers, what evidence beyond test accuracy should decide between them? We answer it with one controlled experiment that pairs three established CNNs with three lightweight YOLO classifiers, trained under one protocol on the same split. YOLO models are widely used for medical detection [23, 24] and have been applied to TBX11K as detectors [25], but their classification variants have rarely been compared with CNNs on equal terms.

The study addresses two research questions:

- **RQ1.** Do the image regions that drive each model’s TB prediction coincide with the lesions marked by radiologists?
- **RQ2.** How do lightweight YOLO classifiers compare with transfer-learned CNNs in accuracy, robustness and efficiency?

The contributions are:

1. **An equal-protocol CNN versus YOLO comparison**, including the first, to our knowledge, YOLO12n classifier on TB chest X-rays, and an ablation showing that its weak results come from training without pretrained weights.
2. **A variance audit.** Paired McNemar tests with Holm correction and four training runs per CNN show that run-to-run spread exceeds the differences between architectures.
3. **A quantitative localisation audit.** Grad-CAM maps are scored against TBX11K radiologist boxes with a pointing game, energy-in-box and border energy, separating models that look at lesions from models that look at image borders.
4. **A bidirectional generalisation test with a shortcut probe.** Models are trained on each dataset and tested on the other, and a thumbnail-only classifier measures how much non-pathological signal each dataset carries.
5. **A deployment view.** Thresholds are chosen on validation data, predictive values are reported at 0.5–20% prevalence, and CPU latency and model size are measured.

Section 2 reviews related work. Section 3 describes data, models and the evaluation protocol. Section 4 reports results, Section 5 discusses them, and Section 6 concludes.

# 2 Related work

## 2.1 TB classification on public chest X-ray benchmarks

Lakhani and Sundaram showed in 2017 that an ensemble of pretrained CNNs could classify TB on chest X-rays with AUC 0.99 [4]. Since then, public datasets have driven most work. Shenzhen and Montgomery [7] are small (662 and 138 images). The NIAID/Qatar collection [9] has 4,200 images, and TBX11K [8] adds 11,200 images with a “sick but not TB” class and radiologist bounding boxes. On these data, segmentation-plus-EfficientNet pipelines reach 99.1% accuracy [11], normalisation-free networks 96.9% on TBX11K [10], attention-augmented DenseNet and VGG variants 93–99% [12, 15], and fuzzy or voting ensembles 97–98% [13, 14]. Pasa et al. showed that much smaller networks can match these results at a fraction of the cost [26]. Most of these studies report a single training run, evaluate within one dataset, and present saliency maps qualitatively.

## 2.2 YOLO models for TB imaging

YOLO detectors are widely used in medical imaging [23, 24]. For chest X-rays, Parveen Rahamathulla et al. added a selection focal fusion block to YOLOv8 to detect small TB lesions on TBX11K [25], and Bista et al. used YOLOv7 to localise active and obsolete TB on the same dataset [27]. Most other TB applications of YOLO target sputum-smear microscopy, where bacilli are the objects of interest. Ultralytics also releases image-classification variants of YOLOv8 and YOLO11 [28–30] with about 1.5 M parameters. YOLOv12 [31] adds area attention but ships no pretrained classifier weights. We found no study that compares these classifiers with CNNs under one protocol for TB.

## 2.3 Shortcut learning and generalisation

Geirhos et al. define shortcuts as decision rules that work on standard benchmarks but fail to transfer [20]. Zech et al. found that pneumonia classifiers learned to recognise the hospital of origin, and lost performance at external sites [18]. DeGrave et al. showed that COVID-19 detectors relied on laterality markers and image borders [19]. For TB, Sathitratanacheewin et al. reported that a model trained on Shenzhen lost much of its performance on a Thai hospital dataset [22]. Luo et al. showed that image-level labels encourage shortcuts that lesion-level supervision reduces [21]. Few TB studies test both transfer directions or measure the shortcut signal itself.

## 2.4 Explainability and localisation

Grad-CAM [32] is the most common explanation in TB papers, usually shown on a handful of images. Saliency maps can be insensitive to model weights [33], and on chest X-rays they localise pathology worse than human benchmarks [34, 35]. A 2026 benchmark found that Grad-CAM on TBX11K placed at most 1.9 percentage points more evidence inside TB boxes than a uniform map [36]. A 2026 hybrid RegNetY–ViT model reported that Grad-CAM “effectively localised” TBX11K lesions, without overlap numbers [37]. Quantitative localisation scores per model remain rare in TB work.

## 2.5 Variance and reporting

Bouthillier et al. showed that random seeds and data order can move benchmark results as much as the method itself [16]. Varoquaux and Cheplygina argue that small medical test sets make many published improvements indistinguishable from noise [17]. Neither paired significance tests nor repeated seeds are standard in TB classification studies.

## 2.6 Gap addressed by this study

**Table 1.** Evaluation scope of representative TB chest X-ray studies.

| Study | Data | Models | Repeated runs or significance | Quantitative localisation | Cross-dataset test | Efficiency |
| --- | --- | --- | --- | --- | --- | --- |
| Acharya et al. [10] | TBX11K | NFNet | No | No (Score-CAM shown) | No | No |
| Nafisah and Muhammad [11] | Shenzhen, Montgomery, Belarus | 5 CNNs | 5-fold CV | No | Pooled | No |
| Huy and Lin [12] | Merged 3 datasets | CBAM-DenseNet | No | No | No | No |
| Parveen Rahamathulla et al. [25] | TBX11K | YOLOv8 + SFF detector | No | Detection mAP | No | No |
| Sathitratanacheewin et al. [22] | Shenzhen, Thai hospital | CNN | No | No | Yes, one direction | No |
| Zavrak et al. [36] | TBX11K + 7 others | 27 pretrained models | 3 seeds | Yes, Grad-CAM vs boxes | No | Partial |
| **This study** | TBX11K, NIAID | 3 CNNs, 3 YOLO classifiers | 4 runs per CNN, McNemar + Holm | Yes, 4 scores per model | Yes, both directions + shortcut probe | Yes |

No single prior study combines equal-protocol CNN and YOLO classifiers with variance, localisation, bidirectional transfer and efficiency on the same split.

# 3 Materials and methods

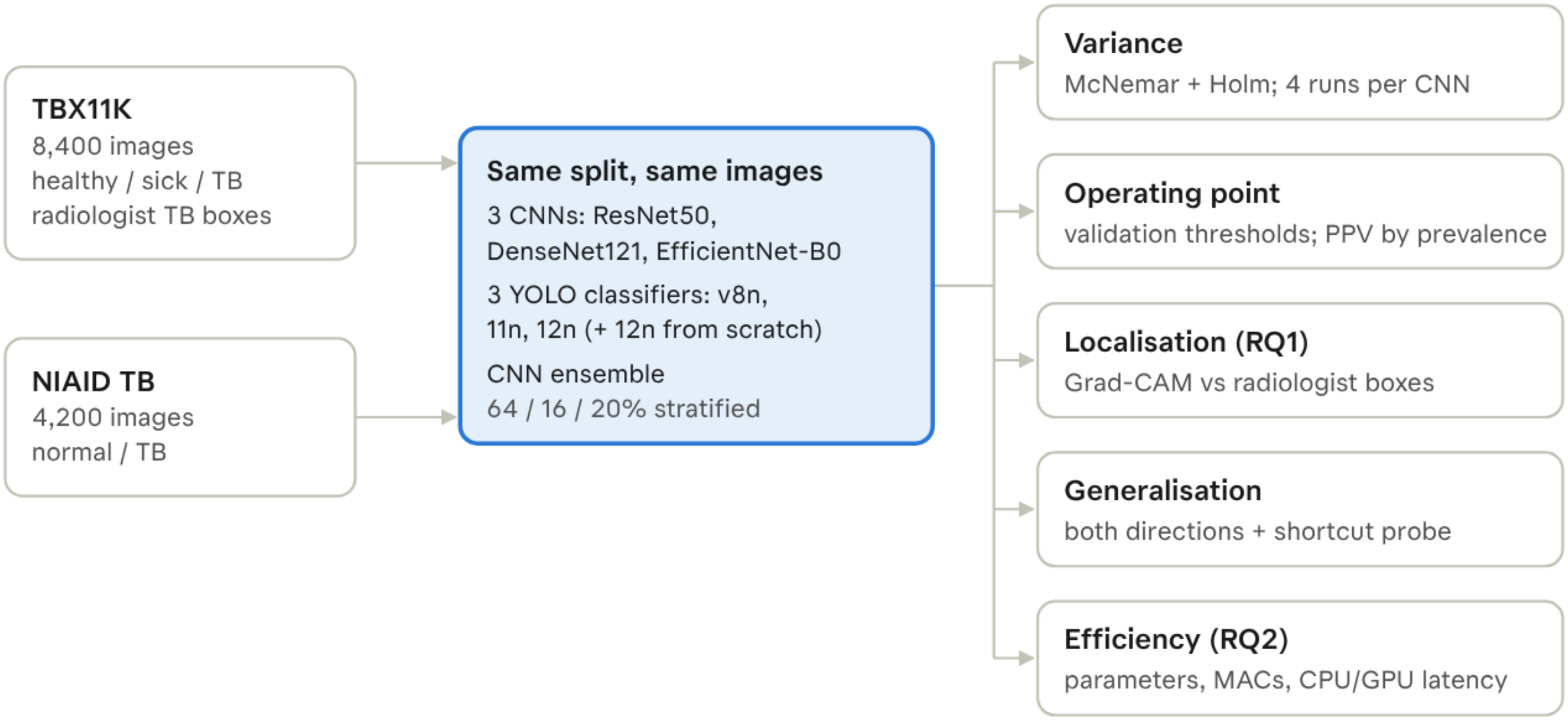

**Figure 1.** Study design. Every model is trained on identical image lists, then judged on five evaluations beyond test accuracy.

## 3.1 Datasets and splits

**TBX11K** [8]: the 8,400 labelled images (3,800 healthy, 3,800 sick-but-not-TB, 800 TB) at $512 \times 512$ pixels. TB images carry radiologist boxes labelled active, latent (obsolete) or uncertain TB. **NIAID TB** [9]: 4,200 images (3,500 normal, 700 TB). Each dataset was split with two stratified shuffle splits (seed 42) into 64% training, 16% validation and 20% test.

**Table 2.** Image counts per split.

| Dataset | Train | Validation | Test |
|---|---|---|---|
| TBX11K (healthy / sick / TB) | 2,432 / 2,432 / 512 | 608 / 608 / 128 | 760 / 760 / 160 |
| NIAID (normal / TB) | 2,240 / 448 | 560 / 112 | 700 / 140 |

All models, CNN and YOLO, used identical image lists (Figure 1). The test sets were used once, for final reporting; thresholds were chosen on validation data.

## 3.2 Models and training

**CNNs.** ResNet50 [38], DenseNet121 [39] and EfficientNet-B0 [40] from torchvision with ImageNet weights, the final layer replaced. Images were resized to $224 \times 224$, normalised with ImageNet statistics, and augmented with horizontal flips and $\pm 10°$ rotations. Training used Adam (learning rate $10^{-4}$), batch size 32, a class-balanced weighted random sampler, cross-entropy loss, up to 10 epochs, and early stopping on validation loss (patience 5), restoring the best weights.

**YOLO classifiers.** YOLOv8n-cls [28] and YOLO11n-cls [29, 30] started from their ImageNet-pretrained classification weights. No pretrained YOLO12n classifier exists, so YOLO12n-cls [31] was built from its configuration file and initialised from the COCO-pretrained YOLO12n detector backbone (342 of 350 tensors transferred). A second YOLO12n-cls was trained from random initialisation as an ablation. YOLO12n-cls was trained on TBX11K only; the other five models were also trained on NIAID. All YOLO models used Ultralytics 8.4 defaults with 224-pixel input, batch size 32, up to 30 epochs and patience 10.

**Ensemble.** The CNN ensemble averages the softmax outputs of the three CNNs.

**Repeated runs.** Each CNN was retrained with seeds 1 and 2 in addition to seed 42. With the original exploratory run, this gives four runs per CNN on the same test set.

Training ran in PyTorch 2.11 on one NVIDIA RTX 5050 Laptop GPU (8 GB).

Figure 2 shows the loss curves of the seed-42 runs. The CNNs reached their lowest validation loss at epochs 7–9 of 10. YOLO validation loss fluctuated from epoch to epoch, and YOLOv8n and YOLO12n kept weights from their last two epochs, so a longer budget might still help them.

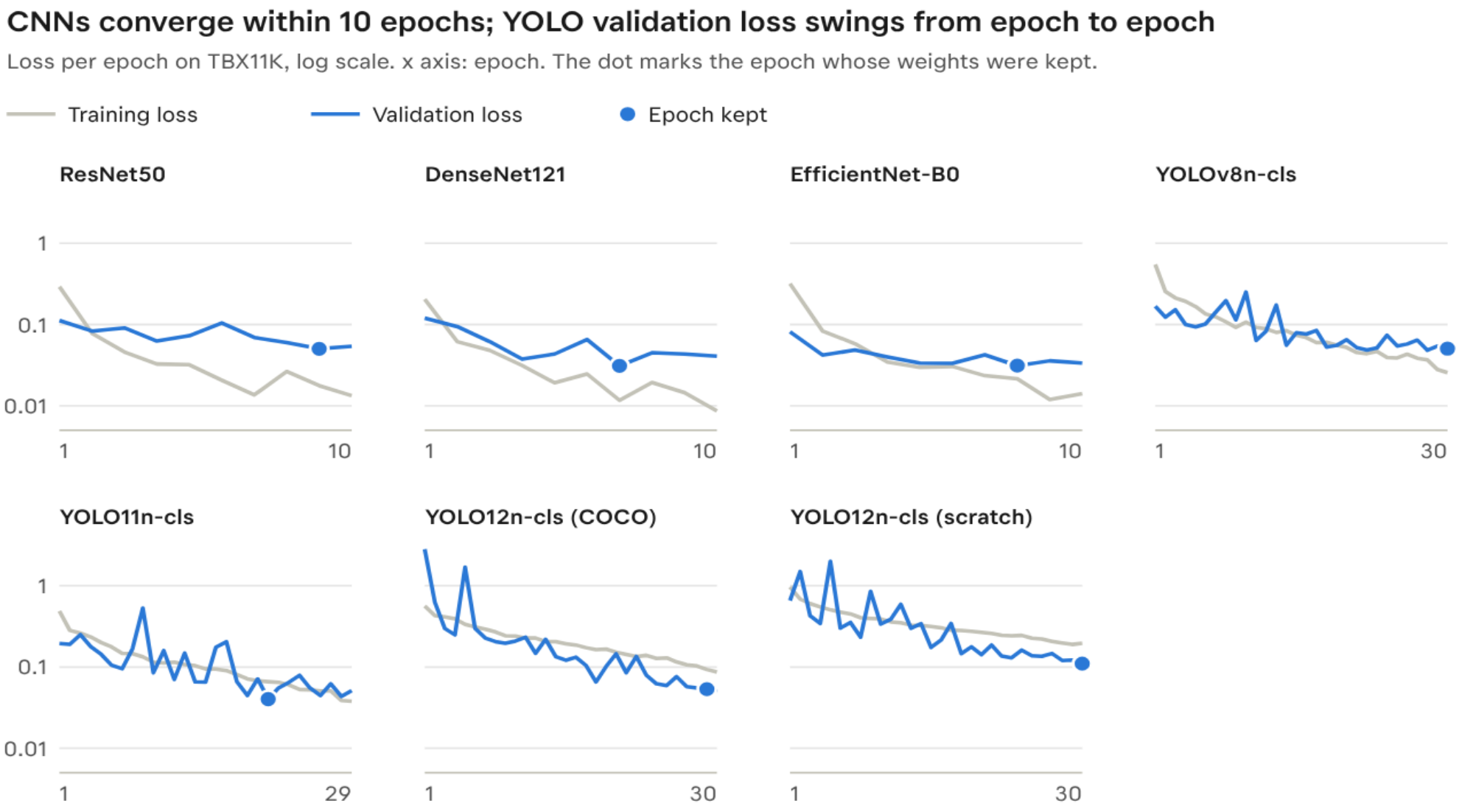

**Figure 2.** Training (grey) and validation (blue) loss per epoch on TBX11K, log scale. CNN weights are restored from the epoch with the lowest validation loss; YOLO weights come from the epoch with the highest validation top-1 accuracy, the Ultralytics default.

## 3.3 Evaluation protocol

**Classification.** Accuracy, macro-F1, Matthews correlation coefficient (MCC), Cohen’s kappa, and one-vs-rest TB AUC and average precision. TB sensitivity and specificity treat TB as positive and the other classes as negative. Proportions carry Wilson 95% intervals; AUC, F1 and MCC carry 2,000-resample bootstrap intervals.

**Significance.** Exact McNemar tests on every pair of models’ correct and incorrect test predictions, with Holm correction across the 28 pairs [41, 42].

**Operating points and prevalence.** Three thresholds on TB probability were chosen on validation data: Youden’s J, screening (validation sensitivity $\geq$ 98%) and confirmatory (validation specificity $\geq$ 99.5%). Positive predictive value (PPV) was computed from test sensitivity and specificity at prevalences of 0.5–20%. Calibration was measured with expected calibration error (ECE) and Brier score [43].

**Error analysis.** Missed TB cases were related to lesion subtype and to total box area as a fraction of the image.

**Localisation (RQ1).** Grad-CAM [32] for the TB class was computed at the last convolutional stage of each model, on the 159 TB test images that have boxes. Four scores compare each map with the radiologist box mask:

- *Pointing game:* the share of images whose CAM maximum falls inside a box.
- *Energy in box:* the share of CAM mass inside the boxes; *energy gain* divides it by the box area fraction, so 1.0 equals a uniform map.
- *Top-20% IoU:* overlap between the top 20% of CAM pixels and the box mask.
- *Border energy:* the share of CAM mass in the outer 12% frame of the image, computed on 300 non-TB test images (150 healthy, 150 sick). Because this frame covers 42% of the image, a uniform map scores 42%; values well above this flag attention on markers, labels and collimation edges.

**Generalisation.** TBX11K-trained models classified all 4,200 NIAID images, with “TB” as positive and “healthy” or “sick” as negative. The five NIAID-trained models classified the 920 healthy and TB images of the TBX11K test set. A *shortcut probe*, a logistic regression on an $8 \times 8$ thumbnail, a 16-bin intensity histogram and image size, was scored with five-fold cross-validation on each dataset. A probe that cannot see lung texture should perform near chance if the labels depend only on pathology.

**Efficiency.** Parameters, multiply–accumulate operations (MACs), weight-file size, and batch-1 latency (mean of 200 runs after 30 warm-up runs) on GPU and on CPU.

# 4 Results

## 4.1 In-domain performance on TBX11K

Five pretrained single models reached 98.6–99.1% accuracy on the 1,680-image TBX11K test set, with overlapping confidence intervals (Table 3). The CNN ensemble scored highest on accuracy (99.2%) and MCC (0.986). EfficientNet-B0 missed the fewest TB cases (4 of 160).

**Table 3.** Test performance on TBX11K (3 classes; TB sensitivity and specificity treat TB as positive). Brackets give 95% intervals.

| Model | Accuracy (%) | MCC | TB AUC | TB sensitivity (%) | TB specificity (%) | TB missed | False TB alarms | ECE |
| --- | --- | --- | --- | --- | --- | --- | --- | --- |
| ResNet50 | 98.6 [98.0–99.2] | 0.977 | 0.998 | 93.8 [88.9–96.6] | 99.5 | 10 | 8 | 0.007 |
| DenseNet121 | 98.6 [98.0–99.2] | 0.977 | 0.999 | 90.0 [84.4–93.8] | 99.9 | 16 | 1 | 0.009 |
| EfficientNet-B0 | 99.1 [98.6–99.5] | 0.984 | 1.000 | 97.5 [93.8–99.0] | 99.5 | 4 | 7 | 0.005 |
| YOLOv8n-cls | 99.0 [98.5–99.5] | 0.983 | 0.999 | 95.0 [90.4–97.4] | 99.7 | 8 | 5 | 0.006 |
| YOLO11n-cls | 99.1 [98.6–99.5] | 0.985 | 0.998 | 96.9 [92.9–98.7] | 99.7 | 5 | 5 | 0.008 |
| YOLO12n-cls (COCO backbone) | 98.3 [97.6–98.9] | 0.970 | 0.997 | 89.4 [83.6–93.3] | 99.7 | 17 | 5 | 0.006 |
| YOLO12n-cls (scratch) | 96.2 [95.2–97.0] | 0.934 | 0.985 | 79.4 [72.5–84.9] | 98.4 | 33 | 24 | 0.009 |
| CNN ensemble | 99.2 [98.7–99.6] | 0.986 | 1.000 | 96.3 [92.1–98.3] | 99.8 | 6 | 3 | 0.006 |

After Holm correction, no pair among the five ImageNet-pretrained single models and the ensemble differed significantly (smallest corrected $p = 0.22$, ResNet50 versus ensemble). YOLO12n with a COCO backbone did not differ significantly from any of them either, although its comparison with the ensemble was borderline (corrected $p = 0.055$). Training YOLO12n from scratch was significantly worse than every other model (all corrected $p < 0.001$); with the pretrained backbone, YOLO12n missed 16 fewer TB cases (17 against 33).

The remaining errors sit between TB and sick-but-not-TB (Figure 3). Across the six pretrained single models and the ensemble, 55 of 66 missed TB cases were called sick-but-not-TB, and 31 of 34 false TB alarms came from sick images. Healthy and TB images were rarely confused.

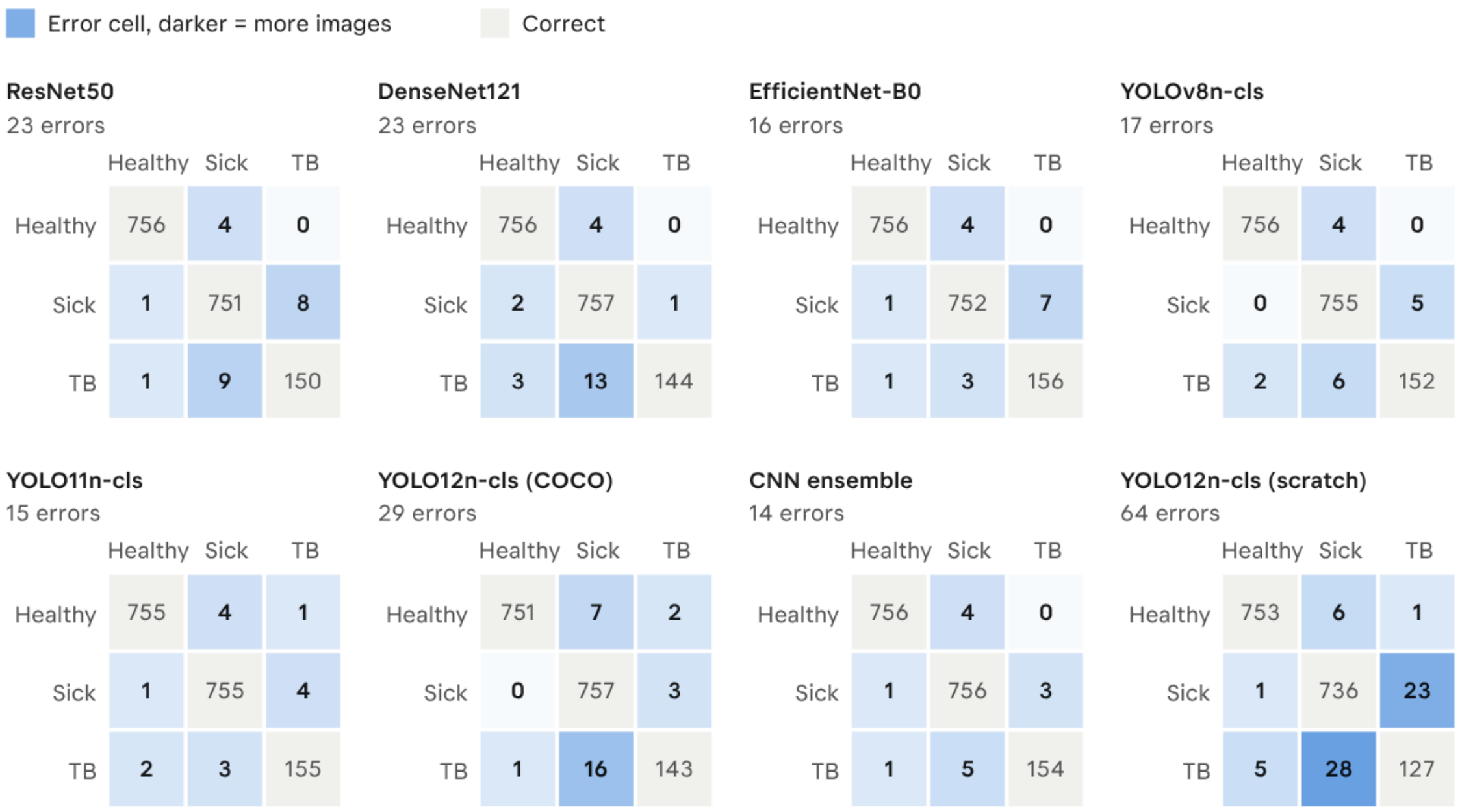

**Figure 3.** Confusion matrices on the 1,680-image TBX11K test set. Rows are true classes and columns predicted classes; shaded cells are errors, darker for more images. “Sick” is the sick-but-not-TB class.

On NIAID, all five models trained there were near perfect: accuracy 99.8–100%, TB AUC 1.000, and at most one miss and one false alarm among 840 test images.

## 4.2 Run-to-run variability

Retraining a CNN with a different seed changed its TB sensitivity more than switching architecture did on average (Figure 4): the three architectures’ mean sensitivities over four runs differ by only 2.0 points. DenseNet121 ranged from 90.0% to 96.9% sensitivity across four runs, and ResNet50 produced between 1 and 18 false TB alarms. Accuracy varied by 0.6–1.1 points per model, against a 0.5-point spread between the five best models. A single-run ranking of these architectures is therefore not reproducible.

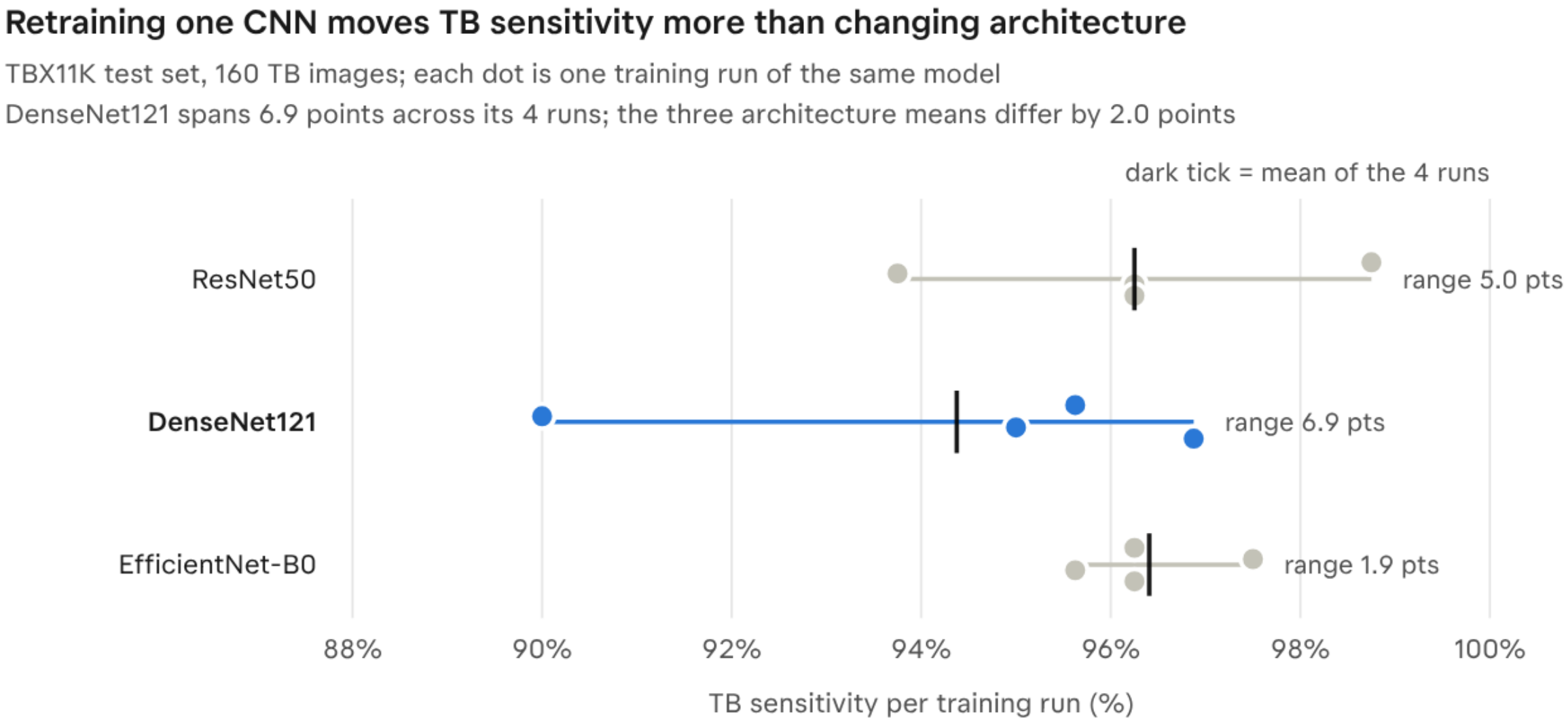

**Figure 4.** TB sensitivity of each CNN across four training runs on the same split and test set.

## 4.3 Operating points and predictive value

The default argmax rule is not the operating point a screening programme would choose. Moving to a validation-selected threshold halved DenseNet121’s missed TB cases, from 16 to 8, at the cost of 4 more false alarms. A screening threshold took YOLOv8n to 1 missed case in 160, with 31 false alarms among 1,520 non-TB images (specificity 98.0%). EfficientNet-B0’s screening threshold improved specificity without losing sensitivity (4 missed, 4 false alarms).

At a realistic screening prevalence of 1%, the share of TB flags that are true TB varied widely despite near-identical accuracy:

**Table 4.** Positive predictive value of a TB flag at screening prevalences, from test sensitivity and specificity at the default rule. Values for 0.5–20% prevalence are in the code repository (outputs/tables/ppv_by_prevalence.csv).

| Model | PPV at 1% prevalence (%) | PPV at 5% prevalence (%) |
| --- | --- | --- |
| DenseNet121 | 93.3 | 98.6 |
| CNN ensemble | 83.1 | 96.2 |
| YOLO11n-cls | 74.8 | 93.9 |
| YOLOv8n-cls | 74.5 | 93.8 |
| YOLO12n-cls (COCO backbone) | 73.3 | 93.5 |
| EfficientNet-B0 | 68.1 | 91.8 |
| ResNet50 | 64.3 | 90.4 |

Calibration error was low for all models (ECE $\leq$ 0.009), partly because accuracy is near the ceiling. Validation thresholds did not always transfer: YOLO11n’s screening threshold, set for $\geq$ 98% validation sensitivity, gave 97.5% on test.

## 4.4 What the models miss

Missed TB cases had smaller lesions. For the five strongest single models, the median annotated lesion area of missed cases was 3.7–6.7% of the image, against 7.8–7.9% for detected cases. Latent (obsolete) TB was detected less reliably than active TB: 85–95% against 90–98% recall, from only 20 latent-only test cases. Three TB images were missed by all five strongest single models, which marks them as candidates for label review.

## 4.5 Localisation of model evidence (RQ1)

Models with near-identical accuracy looked at very different parts of the image (Table 5, Figure 5). YOLOv8n placed its Grad-CAM maximum inside a radiologist box in 53% of TB images, and YOLO12n concentrated twice the chance level of evidence inside the boxes. ResNet50’s maximum fell inside a box in 6% of images, and its energy gain of 0.83 is below what a uniform map would give. On non-TB images, 67% of ResNet50’s evidence sat in the outer 12% of the image, where text labels, markers and collimation edges appear; a uniform map would place 42% there. YOLO12n (49%) was also above this level, EfficientNet-B0 and YOLO11n (41%) were at it, and DenseNet121 and YOLOv8n (34–37%) were below it.

**Table 5.** Grad-CAM agreement with TBX11K radiologist boxes (159 TB test images; boxes cover 9.6% of the image on average). Energy gain of 1.0 equals a uniform map. Border energy is measured on 300 non-TB images; the outer 12% frame covers 42% of the image, so a uniform map scores 42%.

| Model | Pointing game (%) | Energy in box (%) | Energy gain | Top-20% IoU | Border energy, non-TB (%) |
| --- | --- | --- | --- | --- | --- |
| YOLOv8n-cls | 52.8 | 17.1 | 1.55 | 0.16 | 36.8 |
| YOLO12n-cls (COCO backbone) | 46.5 | 18.4 | 1.99 | 0.20 | 49.4 |
| YOLO11n-cls | 32.1 | 12.6 | 1.20 | 0.13 | 41.3 |
| DenseNet121 | 31.4 | 16.3 | 1.64 | 0.21 | 33.8 |
| EfficientNet-B0 | 14.5 | 13.6 | 1.20 | 0.11 | 41.1 |
| ResNet50 | 5.7 | 10.0 | 0.83 | 0.06 | 67.4 |

Even the best model placed only 17–18% of its evidence inside the boxes. Localisation quality did not track accuracy: EfficientNet-B0 had the highest TB sensitivity but the second-lowest pointing game.

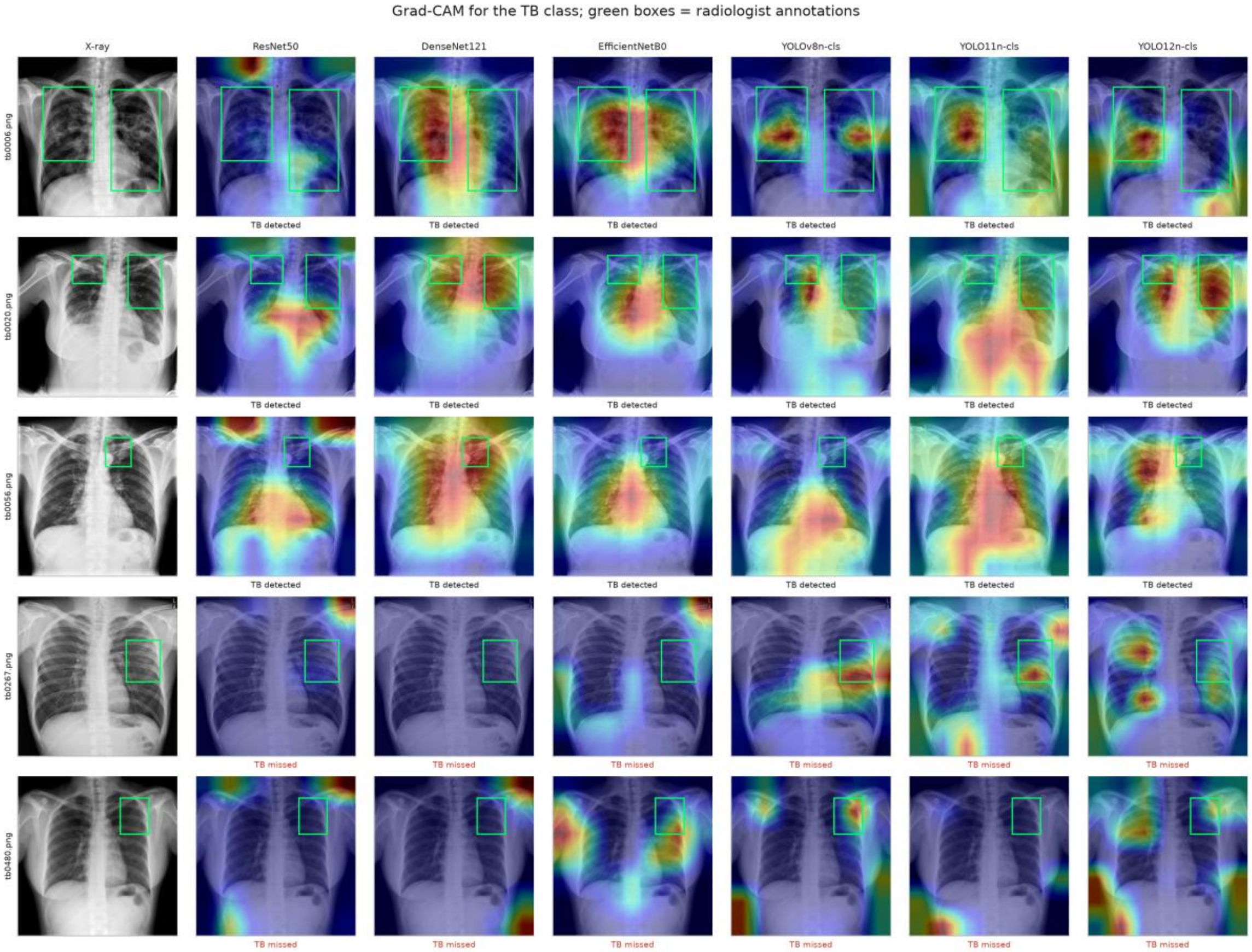

**Figure 5.** Grad-CAM for the TB class on five TBX11K test images (rows), with radiologist boxes in green. The top three rows are detected by every model; the bottom two are missed by every model. ResNet50 concentrates on the mediastinum and image corners, while YOLOv8n and YOLO12n more often peak inside the boxes.

## 4.6 Cross-dataset generalisation and shortcut signal

Performance collapsed when models met the other dataset (Figure 6). TBX11K-trained models detected 22–85% of NIAID TB cases, with specificity 86–97% and AUC 0.65–0.93. ResNet50 transferred best, with 85% sensitivity and AUC 0.93, despite its poor localisation. The five NIAID-trained models detected only 1–8% of TBX11K TB cases, while their in-domain sensitivity was 99–100%.

The shortcut probe explains part of this gap. A logistic regression that sees only an $8 \times 8$ thumbnail and an intensity histogram separated TB from normal with AUC 0.986 on NIAID and 0.974 on TBX11K. In both datasets, TB and non-TB images differ in global appearance as well as in pathology, so near-perfect in-domain scores do not show that a model has learned TB.

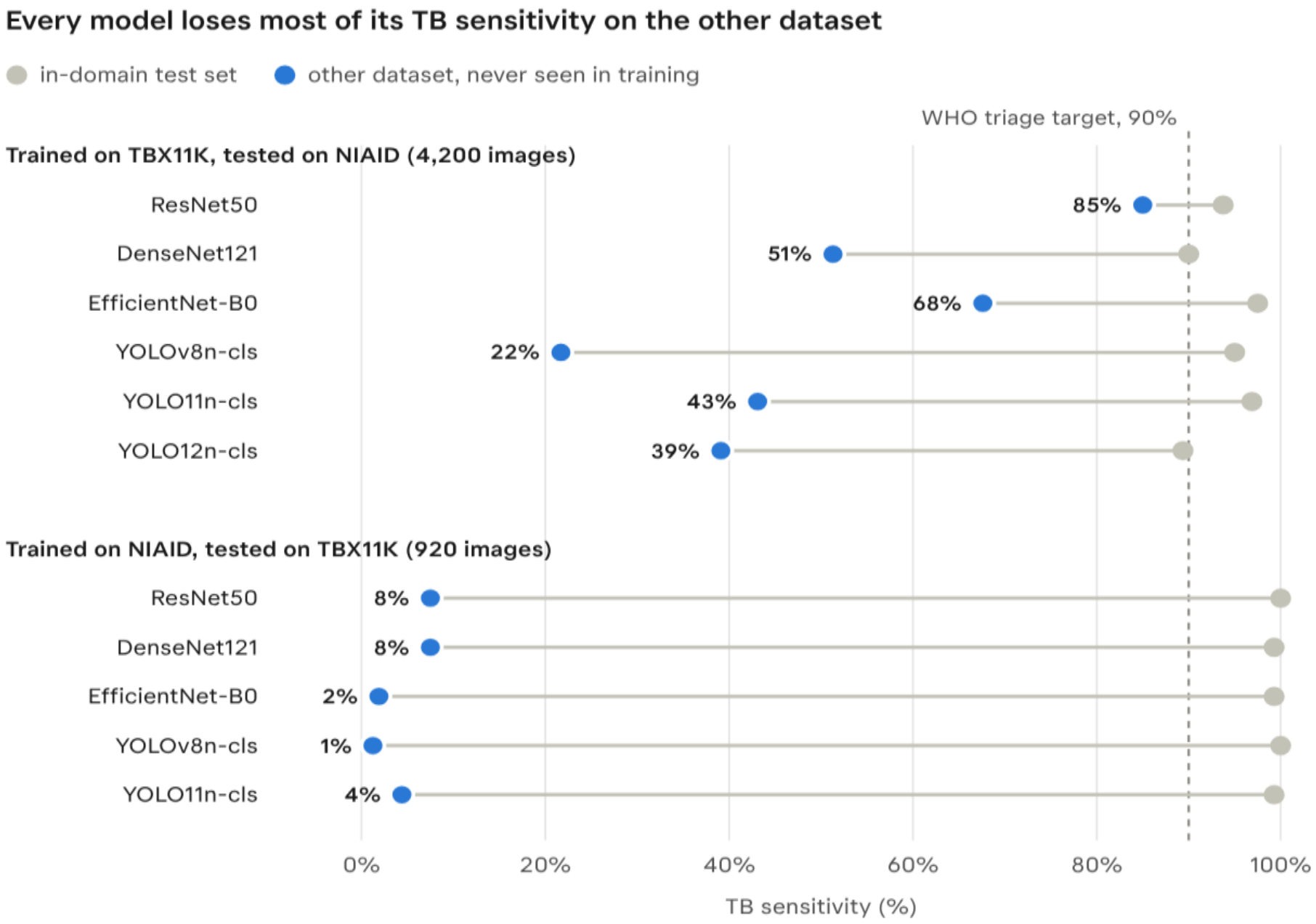

**Figure 6.** TB sensitivity on each model’s own test set (grey) and on the other dataset (blue). TB is the positive class in both directions; for NIAID → TBX11K, the 760 healthy and 160 TB test images are used. YOLO12n-cls was trained on TBX11K only.

## 4.7 Computational cost

The YOLO classifiers matched the CNNs’ accuracy at a fraction of their size and latency.

**Table 6.** Model size and inference cost.

| Model | Parameters (M) | GMACs | Weights (MB) | CPU latency (ms) | GPU latency (ms) | GPU throughput (images/s) |
| --- | --- | --- | --- | --- | --- | --- |
| YOLOv8n-cls | 1.4 | 0.21 | 2.8 | 14.3 ± 3.5 | 2.9 ± 0.1 | 7,127 |
| YOLO11n-cls | 1.5 | 0.20 | 3.0 | 15.0 ± 1.3 | 5.0 ± 0.4 | 5,519 |
| YOLO12n-cls | 1.7 | 0.22 | 3.5 | 23.0 ± 3.3 | 8.0 ± 0.4 | 4,300 |
| EfficientNet-B0 | 4.0 | 0.41 | 15.6 | 36.6 ± 5.7 | 8.3 ± 0.6 | 1,283 |
| DenseNet121 | 7.0 | 2.90 | 27.1 | 65.9 ± 4.4 | 15.1 ± 1.1 | 558 |
| ResNet50 | 23.5 | 4.13 | 90.0 | 55.3 ± 3.2 | 6.3 ± 0.9 | 590 |

YOLO11n reached the same accuracy as EfficientNet-B0 with 38% of its parameters and 41% of its CPU latency. Latencies are the mean ± SD of three repeated benchmarks; CPU latency is batch size 1; GPU throughput is batch size 64 on an RTX 5050 Laptop GPU.

# 5 Discussion

## 5.1 Accuracy no longer separates models

On TBX11K and NIAID, accuracy differences between strong pretrained models are smaller than the noise of training them. The five pretrained single models span 0.5 accuracy points, no pair differs after correction, and one model’s TB sensitivity moves by up to 6.9 points between seeds. Rankings drawn from a single run, the norm in the studies reviewed in Section 2.1, are therefore unreliable. In our own runs, DenseNet121 ranked first among the CNNs in one run and last in another. We recommend that TB classification papers report at least three seeds and a paired test before claiming an improvement.

## 5.2 What should decide between models

The evaluations beyond accuracy separate models where accuracy cannot.

- **Operating point.** DenseNet121 has the lowest sensitivity at the default rule but the highest PPV at 1% prevalence. A programme that values fewer unnecessary referrals would prefer it; one that values fewer missed cases would prefer EfficientNet-B0 or YOLOv8n at a screening threshold. WHO’s minimum target for a TB triage test is 90% sensitivity and 70% specificity [44], which every ImageNet-pretrained model here meets in-domain and none meets on the other dataset.
- **Localisation.** YOLOv8n and DenseNet121 focus on lesions more often than chance; ResNet50 does not. A clinician shown ResNet50’s heatmap would see evidence that does not match the pathology, which undermines trust even when the prediction is right.
- **Cost.** YOLO11n gives the accuracy of EfficientNet-B0 at 41% of the CPU latency and a fifth of the storage, which matters for portable X-ray units with no GPU.

## 5.3 Localisation and transfer pull in different directions

ResNet50 localised worst yet transferred best to NIAID; YOLOv8n localised best yet transferred worst. One explanation is that TBX11K’s TB class differs from NIAID’s in lesion appearance and image source, so a model tuned tightly to TBX11K lesion texture generalises poorly, while a model using broader, global cues happens to align with NIAID’s acquisition differences. Either way, neither good localisation nor good transfer can be inferred from in-domain accuracy. Both have to be measured.

## 5.4 The datasets carry shortcuts

A thumbnail-only classifier reaching AUC 0.986 on NIAID shows that the TB and normal images differ in global properties such as brightness, contrast and framing. This is consistent with NIAID’s construction from several source collections [9]. Shortcut learning in COVID-19 and pneumonia models followed the same pattern [18, 19]. The near-collapse of NIAID-trained models on TBX11K (1–8% sensitivity) is what one would expect if they had learned the source rather than the disease. Near-perfect scores on NIAID should not be taken as evidence of clinical readiness.

## 5.5 Pretraining matters more than YOLO version

The weak YOLO12n result in our earlier exploratory run came from training without pretrained weights. With a COCO backbone, YOLO12n was statistically indistinguishable from the CNNs and had the best energy gain. Comparisons between YOLO generations that mix pretrained and scratch models, as is easy to do when a classifier checkpoint is missing, measure initialisation, not architecture.

# 6 Conclusion

On two widely used public TB datasets, six pretrained CNN and YOLO classifiers are statistically indistinguishable by accuracy, and retraining one model moves its TB sensitivity more than changing architecture does. The answer to RQ1 is that model evidence coincides with radiologist-marked lesions only partly and very unevenly: about half the time for YOLOv8n, almost never for ResNet50. The answer to RQ2 is that YOLOv8n and YOLO11n match CNN accuracy at 2–5× lower CPU latency and up to 16× fewer parameters, and that YOLO12n’s poor reputation in our setting came from missing pretraining. No model generalised across datasets, and a thumbnail-only probe shows why: both datasets encode TB status in global image properties.

We recommend that TB classification studies report repeated runs with paired tests, thresholds chosen on validation data with PPV at realistic prevalence, quantitative localisation against expert annotations, and at least one external test set. Future work should add patient-level splits, lesion-level supervision to reduce shortcuts [21], and prospective evaluation on images from the settings where CAD would be used.